\pdfoutput=1
\documentclass[letterpaper]{article}
\usepackage[preprint]{aaai2027_arxiv}
\usepackage[hyphens]{url}
\usepackage{graphicx}
\usepackage{natbib}
\usepackage{caption}
\usepackage{amsmath}
\usepackage{amssymb}
\usepackage{amsthm}
\usepackage{booktabs}
\usepackage{array}
\usepackage{tabularx}
\usepackage{multirow}
\usepackage{placeins}
\usepackage[teal]{paper-house}
\usepackage[
  colorlinks=true,
  linkcolor=HouseLink,
  citecolor=HouseLink,
  urlcolor=HouseLink,
  breaklinks=true,
  bookmarks=true,
  bookmarksnumbered=true,
  bookmarksopen=true,
  pagebackref=true,
  pdfauthor={Feng Yuan, Dingdu Hu, Xi Xuan, Menglei Hua, Lanfeng Wang, Haoyue Li, Guoping Luo, Yuehua Ye, Xin Gao},
  pdftitle={To Keep or to Drop? Quality-Conditional Set Intervention for Multimodal Generation},
  pdfsubject={Multimodal Generation, Source Reliability, Counterfactual Set Intervention}
]{hyperref}
\renewcommand*{\backref}[1]{}%
\renewcommand*{\backrefalt}[4]{%
  \ifcase #1%
  \or\mbox{\footnotesize\textcolor{HouseMuted}{[p.~#2]}}%
  \else\mbox{\footnotesize\textcolor{HouseMuted}{[pp.~#2]}}%
  \fi}

\newtheorem{proposition}{Proposition}

\newcommand{\bade}{\mathrm{BADE}}
\newcommand{\risk}{\mathcal{R}}
\newcommand{\coverage}{\mathcal{C}}
\newcommand{\subpanel}[1]{\par\smallskip\noindent\textbf{\textit{#1}}\par\vspace{2pt}}
\newcommand{\cistack}[2]{\begin{tabular}[c]{@{}c@{}}#1\\[-2pt]{\small\textcolor{HouseSlate}{#2}}\end{tabular}}
\newcommand{\cistackb}[2]{\begin{tabular}[c]{@{}c@{}}\textbf{#1}\\[-2pt]{\small\textcolor{HouseSlate}{#2}}\end{tabular}}

\title{To Keep or to Drop? Quality-Conditional Set Intervention for Multimodal Generation}
\author{
    Feng Yuan\textsuperscript{\rm 1,2}\equalcontrib,
    Dingdu Hu\textsuperscript{\rm 1,2}\equalcontrib,
    Xi Xuan\textsuperscript{\rm 3,4},
    Menglei Hua\textsuperscript{\rm 5},
    Lanfeng Wang\textsuperscript{\rm 6},\\
    Haoyue Li\textsuperscript{\rm 1,2},
    Guoping Luo\textsuperscript{\rm 7},
    Yuehua Ye\textsuperscript{\rm 8},
    Xin Gao\textsuperscript{\rm 2}\corresponding
}
\affiliations{
    \textsuperscript{\rm 1}School of Biomedical Engineering (Suzhou), Division of Life Science and Medicine, University of Science and Technology of China, Hefei, China\\
    \textsuperscript{\rm 2}Suzhou Institute of Biomedical Engineering and Technology, Chinese Academy of Sciences, Suzhou, China\\
    \textsuperscript{\rm 3}School of Computing, University of Eastern Finland, Finland\\
    \textsuperscript{\rm 4}Beckman Institute for Advanced Science and Technology, University of Illinois Urbana-Champaign, USA\\
    \textsuperscript{\rm 5}School of Interdisciplinary Medicine and Engineering, Harbin Medical University, Harbin, China\\
    \textsuperscript{\rm 6}Tsinghua University, Shenzhen International Graduate School, Shenzhen, China\\
    \textsuperscript{\rm 7}Department of Computer Science, University of British Columbia, Vancouver, Canada\\
    \textsuperscript{\rm 8}The Third Affiliated Hospital of Sun Yat-sen University, Guangzhou, China\\
    \href{mailto:yuanfeng2317@mail.ustc.edu.cn}{yuanfeng2317@mail.ustc.edu.cn}
}

\begin{document}
\maketitle

\begin{abstract}
An available source can degrade a multimodal generator rather than help it,
yet prior work mostly treats reliability via soft weighting or input scoring
rather than as a counterfactual question: does physically deleting that source
improve the synthesized target? We introduce Quality-Conditional Set Intervention (QCSI),
which defines source reliability as the signed fidelity gain of physical
deletion and regeneration paired with an absolute feasibility certificate,
tested through four falsifiable contracts. Combining unary statistics with
target-space relational disagreement, QCSI scores every nonempty subset,
regenerates from the certified beneficial subset minimizing the upper loss bound
under simultaneous Bonferroni feasibility bounds, falls back to certified
keep-all when no drop is beneficial, or abstains when no subset qualifies. On
BraTS MRI (480 patients), label-informed deletion confirms $+0.0341$ SSIM
headroom, while relational and unary evidence complement each other across
spatial versus intensity corruptions. On CodeBrain (420 patients), bias-field
deletion lowers SSIM whereas noise deletion raises SSIM while harming
high-frequency and lesion-boundary fidelity, decoupling utility from corruption
labels. On 90 locked patients, QCSI cuts action regret by 75\% over keep-all
and 52\% over matched soft attenuation, and abstains under negative transfer on
cloudy SEN12MS-CR SAR--optical data. Code is available:
\url{https://github.com/exsinger-hub/QCSI}.
\end{abstract}

\section{Introduction}

Set-conditioned generators synthesize a target modality from an unordered
subset of available inputs, as in missing-sequence MRI synthesis and synthetic
aperture radar (SAR)--optical cloud
removal~\cite{chartsias2018multimodal,ebel2020sen12mscr}.
Accepting any available subset, however, does not imply that every present
source should influence the output: MRI motion or spatial misregistration can
displace lesion boundaries~\cite{zaitsev2015motion,gao2025composite}, whereas
clinical segmentation deployment~\cite{lan2026practice} relies on dependable
inputs and clouds inject false structure.

\begin{figure*}[t]
\centering
\includegraphics[width=\textwidth]{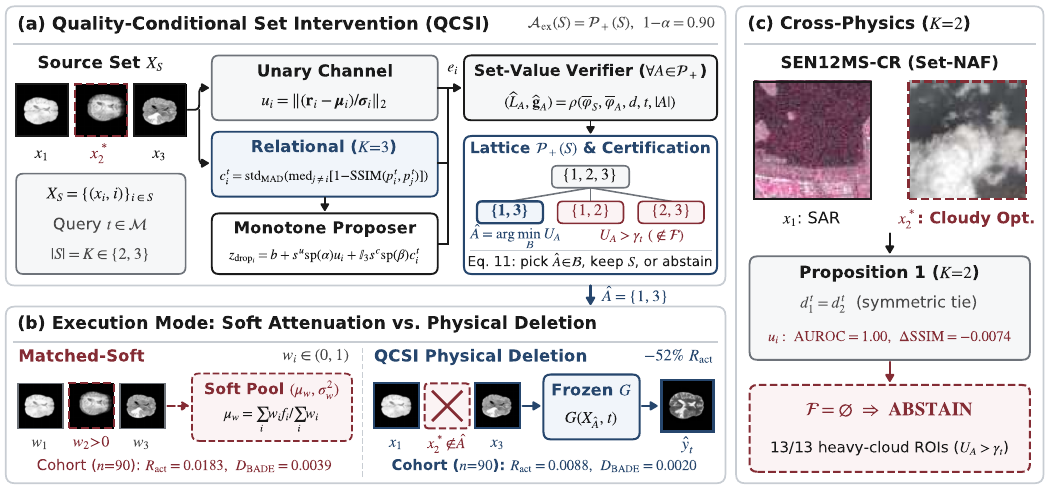}
\caption{QCSI overview. Available sources $X_S$ and target query $t$
map through dual-channel evidence ($u_i$ and MAD-standardized $c_i^t$) and a
signed-monotone proposer to a permutation-invariant subset verifier over
$\mathcal{P}_+(S)$ (singletons also scored, omitted in schematic). Bonferroni
bounds ($1{-}\alpha=0.90$) select the beneficial feasible subset with lowest
loss upper bound for physical regeneration, fall back to certified keep-all
when $\mathcal{B}=\varnothing$ and $S\in\mathcal{F}$, or abstain otherwise.
MRI uses $K\in\{2,3\}$; unary asymmetry resolves symmetric $K=2$ SAR--optical.}
\label{fig:method}
\end{figure*}

Recent work learns instance-specific weights~\cite{tenali2026context,liu2026before},
selects modalities for classification~\cite{du2026inference}, or diagnoses
decision-level dependence on reliability scores~\cite{moon2026quality}, yet
none of these methods operationalize reliability as \emph{counterfactual
generative target utility}.
Soft weights leave every source's computational path active, and a corruption
score only asks whether an input looks defective, not whether removing it
improves the synthesized target. A blurred MRI contrast may still anchor
anatomy, and a cloudy optical image can still carry usable structure;
conversely, an apparently clean source may interact poorly with a specific
generator or target. Recognizing a defect is therefore not equivalent to
knowing the utility of an intervention.

We define source reliability jointly over the tuple (source set, target,
action, generator) as the signed fidelity change produced by physical deletion
and regeneration, paired with an absolute output-feasibility certificate. Four
contracts make this definition falsifiable: harmful-source deletion,
clean-source retention, bounded addition--deletion equivalence (BADE), and
selective risk. Relative gain and absolute feasibility remain decoupled,
because an action can improve over keep-all while still producing an unusable
image.

QCSI implements this formulation through a signed-monotone proposer that
combines unary input statistics with relational evidence extracted from
singleton generator outputs. A permutation-invariant verifier then predicts
raw executable loss across the complete nonempty subset lattice. Simultaneous
Bonferroni bounds (nominal joint coverage 0.90) identify which subsets are both
feasible and beneficial; QCSI executes the certified beneficial subset with
lowest loss upper bound, falls back to certified keep-all when no drop improves
over $S$, or abstains. At $K=2$, symmetric relational disagreement cannot attribute blame, whereas
unary evidence breaks the tie, binding source identity to target outcomes.

Our evaluation spans four tiers, always treating the patient or region of
interest (ROI) as the independent statistical unit. Tier~1 quantifies
recoverable MRI headroom and compares relational versus unary evidence across
corruption families. Tier~2 tests whether deletion utility changes sign across
corruption families under an external generator and checks for cross-metric
side effects. Tier~3 benchmarks the learned QCSI policy against keep-all,
capacity-matched soft attenuation, and external comparators across action
regret and all four contracts, including cross-source modality-consistency
regularization (VIPR). Tier~4 transfers the identical contracts to naturally
cloudy SAR--optical data.

In summary, our contributions are: (i) a falsifiable definition of source
reliability as signed executable utility paired with absolute output
feasibility; (ii) a learned intervention policy combining per-source
evidence, full-lattice loss supervision, simultaneous certification, physical
regeneration, and abstention; and (iii) a four-tier evaluation spanning
premise, mechanism, learned policy, and cross-domain transfer.

\section{Related Work}

\paragraph{Set generation and multimodal fusion.}
Conditional multi-contrast MRI
synthesis~\cite{dar2019image,yuan2026fermatsyn,yuan2026medrag} and flexible
arbitrary-subset
generators~\cite{chartsias2018multimodal,sharma2020mmgan,qi2025unified,zhang2025misaldm,wang2025unisyn,wu2026codebrain}
reconstruct missing sequences, flexible mixture-of-experts architectures route
arbitrary modality combinations~\cite{yun2024flexmoe}, instance-level expert
routing mitigates cross-modal interference~\cite{zhang2026interference},
observability-aware alignment gates heterogeneous missing-modality transfer to
avoid negative transfer~\cite{xiao2026nofree}, and cross-modality
interaction, alignment-, or affinity-aware models strengthen medical lesion
analysis~\cite{gao2025cia,gao2025composite,gao2025wega}. Deep Sets and Set Transformer formalize permutation-invariant set
processing~\cite{zaheer2017deepsets,lee2019settransformer}, while
finite-dimensional sum pooling carries cardinality-dependent
limits~\cite{wagstaff2019limitations}, motivating explicit per-source evidence
before pooling so keep/drop semantics attach to each source.

\paragraph{Conditional reliability and source selection.}
Context-conditioned and uncertainty-aware fusion methods modulate source
influence
continuously~\cite{tenali2026context,liu2026before,zhang2023provable,gao2024aleatoric};
adaptive attention masking, instance-adaptive weighting, token-budget
distillation, and spurious-cue suppression manage noisy or compressed visual
features in knowledge distillation and visual
perception~\cite{lan2025acam,lan2023instance,guo2026tokenbudget,wang2027hull},
while hierarchical consensus improves error tolerance in interactive medical
segmentation~\cite{gao2025safeclick} and dynamic visual focus aids progressive
clinical diagnosis~\cite{zhu2026medeyes}. DyMo and RA-RAG select
inputs for classification or retrieval~\cite{du2026inference,hwang2025rarag},
and related work optimizes modality subsets, calibrates predictions via
removal, or models per-input
credibility~\cite{he2024efficient,ma2023calibrating,sidheekh2025credibility}.
Data Shapley, hierarchical coalition Shapley values, influence functions, and
causal failure tracing attribute errors or value individual examples,
coalitions, and inputs~\cite{ghorbani2019data,xiao2026points,koh2017influence,zhu2026craft};
influence-disentangled training and hallucination-guided unlearning facilitate
removing harmful or overfitted source
contributions~\cite{xiao2026influence,zhang2026hallucination}; adaptive causal
reasoning strengthens medical vision--language models~\cite{lin2026models},
absence-inspection benchmarks show vision--language models frequently report
removed essential parts as still visible~\cite{luo2026missingbench}, and
conformal Shapley intervals quantify uncertain modality contributions with
conditional subset-selection guarantees for discriminative
tasks~\cite{chandy2026uncertainty}.
QCSI differs by defining utility as executed generative fidelity change under
a frozen generator, acting over the complete nonempty subset lattice with
physical regeneration, and decoupling relative gain from absolute feasibility
for abstention.

\citet{liu2026before} also use removal-based utility signals, supervising
global and average channel value estimates from modality-removal loss changes
while training final pre-fusion gates end-to-end via task loss, but leave
continuous feature paths active rather than executing physical deletion over
the full subset lattice with joint feasibility certification and abstention. In
Table~\ref{tab:policy} (Panel~B), our unary-threshold ablation isolates
single-channel hard deletion, while the matched-soft arm isolates execution
mode under shared evidence.

\paragraph{Selective abstention and cloud removal.}
Selective prediction couples coverage to retained
risk~\cite{geifman2017selective}, while conformal risk control calibrates
expected monotone scalar loss under exchangeability rather than certifying an
entire synthesized image jointly~\cite{angelopoulos2024conformal}. In remote sensing and multimodal Earth observation~\cite{ma2026eo},
SEN12MS-CR provides naturally cloudy optical, SAR, and clear-optical triplets,
with DSen2-CR serving as a standard fixed two-source
reference~\cite{ebel2020sen12mscr,meraner2020dsen2cr}. QCSI instantiates the
exact same keep/drop contracts in this physically distinct domain.

\section{Problem Formulation}

Let $\mathcal{M}$ denote the set of source roles: either MRI contrasts or
SAR and cloudy optical inputs paired with a fixed clear-optical target. Each
intervention case supplies an unordered source set $X_S$ of initial
cardinality $K=|S|\in\{2,3\}$ and a target query $t$, producing a baseline
prediction $\hat{y}_t$:
\begin{equation}
\begin{aligned}
X_S&=\{(x_i,i):i\in S\},\quad S\subseteq\mathcal{M},\ K=|S|\in\{2,3\},\\
\hat{y}_t&=G(X_S,t).
\end{aligned}
\end{equation}
The executable action lattice consists of all nonempty retained subsets of
$S$ (including singletons):
\begin{equation}
\mathcal{A}_{\rm ex}(S)=\mathcal{P}_+(S)=\{A:A\subseteq S,\ A\ne\emptyset\},
\label{eq:lattice}
\end{equation}
which yields three actions for $K=2$ and seven for $K=3$, including physical
double-drop to a singleton. Abstention emits no image. Given a target loss
$\ell$, each subset $A$ induces a raw executable loss $L_A$, a signed gain
$\Delta_A$ over keep-all, and a leave-one-out source utility $U_i^t(S)$:
\begin{equation}
\begin{aligned}
L_A&=\ell(G(X_A,t),y_t),&
\Delta_A&=L_S-L_A,\\
U_i^t(S)&=\Delta_{S\setminus\{i\}}.
\end{aligned}
\label{eq:utility}
\end{equation}
Positive $\Delta_A$ favors executing $A$, whereas negative $\Delta_A$
indicates that the removed source(s) were jointly beneficial. Source $i$ is
\emph{counterfactually harmful} only when $U_i^t(S)>\delta_{\rm gain}$ for a
frozen gain margin $\delta_{\rm gain}$; a corruption label alone never
defines harm. While $U_i^t(S)$ resembles a Shapley
marginal~\cite{ghorbani2019data}, it evaluates an inference-time input to a
fixed generator rather than a training datum.

Raw loss $L_A$ orders actions. Output certification instead relies on
the patient-macro 95th-percentile clean-loss envelope $\tau_{k,t}$ (estimated
from clean training cases with $k$ retained sources) and frozen,
cardinality-independent thresholds $\gamma_t$ and $\gamma_{m,t}$ for primary
loss and structural guardrails $g_{m,A}$:
\begin{equation}
\begin{aligned}
R_A&=L_A-\tau_{|A|,t},\\
F_A&=\mathbb{I}\!\left[L_A\leq\gamma_t\ \land\ R_A\leq 0\
\land\ g_{m,A}\leq\gamma_{m,t}\ \forall m\right].
\end{aligned}
\label{eq:residual-risk}
\end{equation}
The cardinality residual $R_A$ governs absolute feasibility $F_A$ only; it
never ranks actions or enters regret. Recoverability is $\max_A F_A$. When no
action is feasible, QCSI abstains. Otherwise, the \emph{executable-loss
oracle} minimizes raw $L_A$ over feasible actions ($F_A=1$), breaking ties
within equivalence band $\varepsilon_L$ in favor of larger $|A|$ and then
canonical source order. This minimal-intervention rule protects clean retention without conflating
cardinality shifts with utility.

Four falsifiable contracts evaluate this framework. \textbf{Deletion} requires
realizing feasible gain whenever $U_b^t(S)>\delta_{\rm gain}$.
\textbf{Retention} requires clean source addition to be non-inferior and
rarely dropped. \textbf{BADE} (bounded addition--deletion equivalence) requires
$D_{\bade}=1-\mathrm{SSIM}(G(X_{\hat{A}},t),G(X_C,t))$ to remain small across
accepted cases after adding a harmful source $b$ to a clean set $C$
($S=C\cup\{b\}$) and applying the policy (zero whenever deterministic
regeneration recovers $\hat{A}=C$, and generally nonzero when a different
subset or soft weighting alters the output). \textbf{Selective generation}
requires lowering retained risk $\risk$ at matched coverage $\coverage$ under a
common refusal cost.

\begin{proposition}[Two-source relational tie, informal]
\label{prop:k2-sym}
For $K=2$, any symmetric pairwise relational score such as $d_i^t$ in
Eq.~\eqref{eq:rel} yields $d_1^t=d_2^t$ without source-role priors or external
cues: swapping source identities leaves the unordered relation unchanged while
reversing the correct drop. Unlike Byzantine consensus with unsigned oral
messages, where three peers cannot tolerate one
traitor~\cite{lamport1982byzantine}, metric separation in target space lets a
$K=3$ set break this tie whenever the two clean sources agree more closely in
target space than either agrees with the corrupted source. At $K=2$, the
relational score alone cannot identify which source to drop; unary cues are
required, else Eq.~\eqref{eq:certified-policy} keeps all or abstains.
\end{proposition}

\section{Quality-Conditional Set Intervention}

QCSI (Figure~\ref{fig:method}) combines generator-executed raw-loss
supervision over the full subset lattice, a signed-monotone proposer, and a
permutation-invariant verifier. Both heads condition on the frozen domain
generator $d$; encoders and heads are never shared across domains.

\paragraph{Set generator and dual-channel evidence.}
The MRI generator maps each $256{\times}256$ slice to a feature map
$f_i=E_d(x_i)\in\mathbb{R}^{256\times 64\times 64}$ on a $64{\times}64$
spatial grid. HeMIS aggregates feature means and
variances~\cite{havae2016hemis}, and a target-conditioned FiLM-UNet decodes
every legal subset~\cite{perez2018film}. Fixed unary evidence summarizes
source gradient energy $g_i$, foreground intensity quantiles $q^+$, and
foreground coverage $\rho_i$, standardized against clean training statistics
$(\boldsymbol{\mu}_i,\boldsymbol{\sigma}_i)$ of the same source role:
\begin{equation}
\begin{aligned}
\mathbf{r}_i&=[g_i,q_{.1}^+,q_{.5}^+,q_{.9}^+,\rho_i],\\
g_i&=\mathbb{E}\|\nabla x_i\|_2^2,\quad
\rho_i=|\{p:x_i(p)>0\}|/(HW),\\
u_i&=\|(\mathbf{r}_i-\boldsymbol{\mu}_i)/\boldsymbol{\sigma}_i\|_2.
\end{aligned}
\label{eq:unary}
\end{equation}
To capture target-space disagreement without losing source identity, singleton
generator outputs $p_i^t=G(X_{\{i\}},t)$ provide pairwise relational evidence
standardized by training-clean median $m_{t,K}$ and median absolute deviation
$\mathrm{MAD}_{t,K}$:
\begin{equation}
\begin{aligned}
d_i^t&=\underset{j\in S\setminus\{i\}}{\operatorname{median}}
\left[1-\mathrm{SSIM}(p_i^t,p_j^t)\right],\\
c_i^t&=(d_i^t-m_{t,K})/
\max(1.4826\,\mathrm{MAD}_{t,K},\epsilon).
\end{aligned}
\label{eq:rel}
\end{equation}

\paragraph{Responsibility proposal and subset-value supervision.}
During training, the frozen generator executes every $A\in\mathcal{P}_+(S)$ to
obtain structural similarity (SSIM) loss
$L_A=1-\mathrm{SSIM}(G(X_A,t),y_t)$~\cite{wang2004ssim}. Letting
$L^{\rm tr}_{\min}=\min_{A\in\mathcal{P}_+(S)} L_A$ denote the unconstrained
training subset minimum (distinct from the feasible-domain oracle in
Eq.~\eqref{eq:regret}) and $\delta=0.002$ the indifference tolerance, each
action incurs excess loss
\begin{equation}
C_A=\max(0,L_A-L^{\rm tr}_{\min}-\delta),
\label{eq:cost}
\end{equation}
which grounds supervision in executable target quality rather than corruption
labels. Fixing $z_{\rm keep}=0$, the proposer scores each single-source
removal as
\begin{equation}
\begin{aligned}
z_{\mathrm{drop}_i}
&=b_{d,t,K}+s^u_{d,t,K}\mathrm{softplus}(\alpha_{d,t,K})u_i\\
&\quad+\mathbb{I}[K=3]s^c_{d,t}\mathrm{softplus}(\beta_{d,t})c_i^t,
\end{aligned}
\label{eq:head}
\end{equation}
where orientations $s^u_{d,t,K}$ and $s^c_{d,t}$ are frozen from executed
training gains without corruption labels. This preserves within-channel
monotonicity while allowing a higher defect score to oppose deletion when a
source remains helpful. Over the single-drop neighborhood
$\mathcal{A}_1(S)=\{S\}\cup\{S\setminus\{i\}:i\in S\}$,
$\pi_\phi=\mathrm{softmax}([z_{\rm keep},\{z_{\mathrm{drop}_i}\}_{i\in S}])$
minimizes the balanced routing cost
\begin{equation}
\mathcal{L}_{\rm route}=\sum_n\omega_n
\sum_{A\in\mathcal{A}_1(S_n)}
\pi_\phi(A\mid S_n,t_n,d_n)C_{n,A},
\label{eq:router}
\end{equation}
where weights $\omega_n$ equalize cell, corruption family, severity, cohort,
target, and patient before normalizing. On MRI, the proposer uses 20 trainable scalars (eight each of $b_{d,t,K}$ and
$\alpha_{d,t,K}$, four $\beta_{d,t}$), disabling $c_i^t$ at $K=2$
(Proposition~\ref{prop:k2-sym}).

The subset-value verifier encodes each source feature vector
$e_i=[u_i,\mathbb{I}[K=3]c_i^t,z_{\mathrm{drop}_i}]$ through a shared encoder
$\varphi$ and predicts raw loss and guardrails for every canonical
$A\in\mathcal{P}_+(S)$:
\begin{equation}
\begin{aligned}
(\widehat{L}_A,\widehat{\mathbf{g}}_A)&=\rho\!\left(
 \operatorname{mean}_{i\in S}\varphi(e_i),
 \operatorname{mean}_{i\in A}\varphi(e_i),d,t,|A|\right),\\
\widehat{\Delta}_A&=\widehat{L}_S-\widehat{L}_A,\qquad
\widehat{R}_A=\widehat{L}_A-\tau_{|A|,t}.
\end{aligned}
\label{eq:subset-value}
\end{equation}
Shared encoding and symmetric pooling ensure presentation invariance while
keeping action identities equivariant. Training-only patient-balanced
regression fits raw $L_A$ and prespecified guardrails directly, while gain and
residual follow by identity. All networks, envelopes, and absolute thresholds
are frozen prior to validation calibration.

\begin{figure}[t]
\centering
\includegraphics[width=\columnwidth]{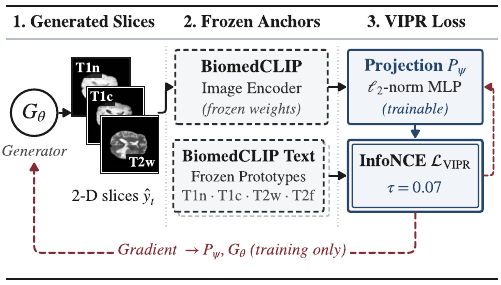}
\caption{VIPR training. MRI-only, training-only InfoNCE ($\tau=0.07$) on 2-D
slices uses frozen BiomedCLIP image/text anchors (not detached from $G_\theta$)
to supervise $P_\psi$ and $G_\theta$ (\S\ref{sec:policy-eval}).}
\label{fig:vipr-overview}
\end{figure}

\begin{table*}[t]
\centering
\small
\setlength{\tabcolsep}{5pt}
\subpanel{A. Claim--evidence map}
\begin{tabularx}{\textwidth}{l >{\hsize=1.04\hsize\raggedright\arraybackslash}X >{\hsize=0.96\hsize\raggedright\arraybackslash}X c}
\toprule
\rowcolor{HouseHeaderTint}
\textbf{Claim} & \textbf{Scientific question} & \textbf{Evidence source} & \textbf{Primary statistic} \\
\midrule
\textbf{C1} & Can an available source be harmful? & Label-informed MRI deletion & Patient-paired $\Delta$SSIM \\
\textbf{C2} & Which corruptions benefit from relational evidence? & Family-aware relational--unary analysis & Patient-bootstrap $\Delta$AUROC \\
\textbf{C3} & Does a corruption label determine deletion utility? & Controlled CodeBrain interventions & Signed $\Delta$SSIM by family \\
\textbf{C4} & Does one global metric certify fidelity? & Cross-metric intervention analysis & Joint SSIM / freq. / lesion $\Delta$ \\
\textbf{C5} & Do the contracts span imaging physics? & Natural-cloud SAR--optical instantiation & ROI-paired utility/evidence \\
\bottomrule
\end{tabularx}

\subpanel{B. Evidence domains}
\begin{tabularx}{\textwidth}{l c >{\raggedright\arraybackslash}X c c}
\toprule
\rowcolor{HouseHeaderTint}
\textbf{Domain} & \textbf{Unit} & \textbf{Sources/$K$ and target} & \textbf{Corruption} & \textbf{Evaluated cohort} \\
\midrule
\textbf{MRI premise} & patient & four contrasts, $K=3$; held-out contrast & six synthetic families & 480 patients \\
\textbf{MRI cross-generator} & patient & two available sources; target-hidden output & five synthetic families & 420 patients \\
\textbf{SAR--optical} & ROI & SAR/cloudy optical, $K=2$; clear optical & natural cloud & 43 held-out ROIs \\
\bottomrule
\end{tabularx}
\caption{Experimental evidence map. Claims are paired with their primary
decision statistic and evaluated domain; the patient or ROI is always the
independent statistical unit.}
\label{tab:claim-test}
\end{table*}

\paragraph{Certification, execution, and matched-soft comparator.}
QCSI scores all three ($K=2$) or seven ($K=3$) lattice actions in a single
pass. Patient-disjoint simultaneous calibration targets nominal joint coverage
$1-\alpha=0.90$ via Bonferroni adjustment across the lattice (seven actions
$\times$ 1--3 guardrails at $K=3$), returning upper loss and guardrail bounds
$U_A, U^g_{m,A}$ and gain lower bound $B_A$ such that $L_A\leq U_A$,
$\Delta_A\geq B_A$, and $g_{m,A}\leq U^g_{m,A}$ hold at their adjusted levels.
Define the certified feasible set $\mathcal{F}$ and certified beneficial drop
set $\mathcal{B}$ as
\begin{equation}
\begin{aligned}
\mathcal{F}&=\{A:U_A\leq\gamma_t,\ U_A-\tau_{|A|,t}\leq 0,\
U^g_{m,A}\leq\gamma_{m,t}\ \forall m\},\\
\mathcal{B}&=\{A\in\mathcal{F}:A\subsetneq S,\ B_A>\delta_{\rm gain}\}.
\end{aligned}
\label{eq:certified-policy}
\end{equation}
If $\mathcal{F}=\varnothing$, QCSI abstains even when an uncertified action
shows positive $B_A$. If $\mathcal{B}=\varnothing$, it executes certified
keep-all or abstains when keep-all is unsafe. Otherwise, it minimizes $U_A$ over $\mathcal{B}$, breaking $\varepsilon_L$ ties
by $|A|$ then source order.

To isolate the execution-mode effect, our \emph{matched-soft} comparator
shares identical evidence, value-model capacity, cases, seeds, optimization,
and calibration. Instead of physically zeroing dropped sources, it forms
subset weights $\pi(A)\propto\exp(-\widehat{L}_A/T)$ ($T=1.0$, tuned on
calibration grid $\{0.5,1.0,2.0\}$) and aggregates source features via
marginal support $w_i=\sum_{A:i\in A}\pi(A)\in(0,1)$:
\begin{equation}
\mu_w=\frac{\sum_i w_i f_i}{\sum_i w_i},\qquad
\sigma_w^2=\frac{\sum_i w_i (f_i-\mu_w)^2}{\sum_i w_i}.
\label{eq:soft-arm}
\end{equation}
Physical deletion, by contrast, removes every computational path from dropped
sources during final regeneration.

All decision thresholds are frozen from clean statistics prior to held-out
evaluation: $\delta=0.002$ SSIM, $\delta_{\rm gain}=0.005$ SSIM,
$\varepsilon_L=0.002$ SSIM, absolute loss ceiling
$\gamma_t=1-q_{0.05}(\mathrm{SSIM})$ (one minus the fifth percentile of
training keep-all SSIM), cardinality-conditional clean-loss envelopes
$\tau_{k,t}$, and analogous clean keep-all percentiles for each guardrail
$\gamma_{m,t}$. None of these quantities are tuned on held-out data.

Finally, our MRI-only cross-source modality-consistency regularizer (VIPR;
Figure~\ref{fig:vipr-overview}) applies InfoNCE~\cite{oord2018cpc}
($\tau=0.07$) to 2-D generated slices through frozen
BiomedCLIP~\cite{zhang2024biomedclip} image embeddings and frozen per-modality
text prototypes via a trainable $\ell_2$-normalized projection $P_\psi$,
related in spirit to foundation-model anchoring in medical representation
learning~\cite{zhu2026anatomy}. Gradients update only $P_\psi$ and $G_\theta$ during training; the QCSI
inference procedure is unchanged.

\section{Experiments}

\subsection{Experimental Setup}

\begin{table}[t]
\centering
\small
\setlength{\tabcolsep}{3.5pt}
\begin{tabularx}{\columnwidth}{l >{\hsize=0.85\hsize\centering\arraybackslash}X >{\hsize=1.15\hsize\centering\arraybackslash}X}
\toprule
\rowcolor{HouseHeaderTint}
\textbf{Metric} & \textbf{Oriented $\Delta\uparrow$} & \textbf{95\% CI} \\
\midrule
\tablegroup{3}{Global and frequency fidelity}\\
SSIM & $+0.0016$ & $[-0.0025,\phantom{-}0.0058]$ \\
HFEN & $-0.0010$ & $[-0.0102,\phantom{-}0.0092]$ \\
HF retention & \cellcolor{HouseCoralTint}$-0.0827^{*}$ & \cellcolor{HouseCoralTint}$[-0.1046,-0.0613]$ \\
Contrast closeness & $-0.0039$ & $[-0.0182,\phantom{-}0.0115]$ \\
Foreground bias & $-0.0049$ & $[-0.0121,\phantom{-}0.0019]$ \\
\midrule
\tablegroup{3}{Local lesion fidelity}\\
Lesion local SSIM & $+0.0030$ & $[-0.0050,\phantom{-}0.0111]$ \\
Lesion boundary & \cellcolor{HouseCoralTint}$-0.0101^{*}$ & \cellcolor{HouseCoralTint}$[-0.0166,-0.0029]$ \\
\bottomrule
\end{tabularx}
\caption{Generator qualification. Candidate FiLM-UNet minus reference generator
on 3,360 cases / 420 patients; higher oriented $\Delta$ is better (error
metrics sign-flipped; HFEN: high-frequency error norm; $^{*}$: 95\% CI excludes
zero).}
\label{tab:backbone}
\end{table}

Table~\ref{tab:claim-test} pairs our five scientific claims with their
decision statistics and evaluation domains. Multi-contrast MRI tests headroom, corruption-family dependence, and signed
external-generator utility, whereas SAR--optical provides a natural-cloud
$K=2$ test. All statistics and splits were frozen prior to evaluation.

Bootstrap resampling operates strictly after within-unit aggregation so that
slices and patches never inflate effective sample size. MRI experiments use
10,000 patient-bootstrap draws and evaluate shared encoder/FiLM-UNet models
alongside CodeBrain, UniSyn, and
MISA-LDM~\cite{wu2026codebrain,wang2025unisyn,zhang2025misaldm}. SAR--optical
experiments use Set-NAF with 2,000 ROI-bootstrap draws (seed 2027) alongside
the official DSen2-CR checkpoint~\cite{meraner2020dsen2cr}. External baselines use published checkpoints and validation inference configs
without held-out tuning.

\paragraph{Data splits and evidence roles.}
Generator training (BraTS 242 patients, ISLES 28 patients), proposer/verifier
training (78-patient calibration subset), threshold calibration, and held-out
evaluation are strictly patient-disjoint. The 480-patient BraTS-derived
premise cohort is partitioned into 390 calibration patients (for
$\tau_{k,t},\gamma_t,\gamma_{m,t},U_A,B_A$) and a locked 90-patient policy
test set (Table~\ref{tab:policy}), read once. An independent 420-patient
cross-generator cohort with zero overlap against the premise cohort is read
once for generator qualification (Table~\ref{tab:backbone}) and
cross-generator deletion analysis (Table~\ref{tab:router}). On SEN12MS-CR, the
43 held-out ROIs in the leakage-free 114/18/43 split are read once with
eligibility frozen beforehand~\cite{ebel2020sen12mscr}.

\begin{table}[t!]
\centering
\small
\setlength{\tabcolsep}{2.5pt}
\subpanel{A. Executed intervention premise ($n=96$ patients/cell)}
\begin{tabularx}{\columnwidth}{l >{\hsize=0.80\hsize\centering\arraybackslash}X >{\hsize=1.20\hsize\centering\arraybackslash}X}
\toprule
\rowcolor{HouseHeaderTint}
\textbf{Endpoint} & \textbf{$\Delta$SSIM $\uparrow$} & \textbf{95\% CI} \\
\midrule
Known-corruption deletion & \best{$+0.0341$} & $[0.0316,0.0367]$ \\
Misregistration deletion & \second{$+0.0293$} & $[0.0270,0.0316]$ \\
Clean-source addition & $+0.0079$ & $[0.0071,0.0086]$ \\
\bottomrule
\end{tabularx}

\subpanel{B. Relational minus unary discrimination ($n=480$ patients)}
\setlength{\tabcolsep}{1.8pt}
\begin{tabularx}{\columnwidth}{>{\raggedright\arraybackslash}X c c c}
\toprule
\rowcolor{HouseHeaderTint}
\textbf{Family} & \textbf{$\Delta$AUROC$\uparrow$} & \textbf{95\% CI} & \textbf{Holm $p$} \\
\midrule
Subject swap & \best{$+0.4195^{*}$} & $[0.3879,0.4470]$ & ${<}0.0001$ \\
Misregistration & \second{$+0.1604^{*}$} & $[0.1369,0.1868]$ & ${<}0.0001$ \\
Motion & $-0.0252$ & $[-0.0728,0.0206]$ & $0.5462$ \\
Bias field & $-0.0948^{*}$ & $[-0.1212,-0.0684]$ & ${<}0.0001$ \\
Reg.\ dropout & $-0.1645^{*}$ & $[-0.1868,-0.1415]$ & ${<}0.0001$ \\
Noise & $-0.3130^{*}$ & $[-0.3310,-0.2971]$ & ${<}0.0001$ \\
\midrule
Equalized mean & $-0.0029$ & $[-0.0318,0.0253]$ & $0.8195$ \\
Pooled mean & $-0.0142$ & $[-0.0370,0.0118]$ & -- \\
\bottomrule
\end{tabularx}
\caption{MRI intervention premise and family-aware evidence. Positive
$\Delta$SSIM favors deletion (add-source row measures gain from adding a clean
source) and positive $\Delta$AUROC (area under the ROC curve) favors relational
evidence. $^{*}$: Holm-adjusted $p<0.05$; dark shading indicates best and light
shading indicates second best among positive effects.}
\label{tab:mri-premise}
\end{table}

\begin{figure}[t!]
\centering
\includegraphics[width=0.90\columnwidth]{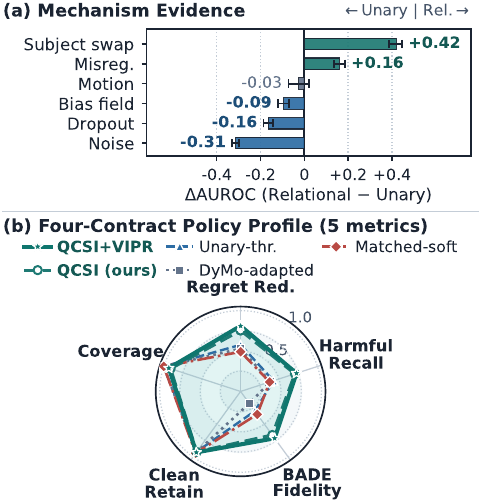}
\caption{Unified quantitative evidence. (a) Mechanism $\Delta$AUROC
(Relational minus Unary, 95\% CI, $n=480$). (b) Four-contract policy profile
across five metrics on 90 locked patients (normalized: $1{-}R_{\rm act}/0.0359$,
HarmRec, $1{-}D_{\rm BADE}/0.006$, $1{-}\mathrm{CleanFD}$, Coverage; higher
coverage alone does not imply safety).}
\label{fig:quant-summary}
\end{figure}

\begin{table}[t!]
\centering
\small
\setlength{\tabcolsep}{1.6pt}
\begin{tabularx}{\columnwidth}{l *{3}{>{\centering\arraybackslash}X}}
\toprule
\rowcolor{HouseHeaderTint}
\textbf{Method} & \textbf{WT Dice$\uparrow$} & \textbf{TC Dice$\uparrow$} & \textbf{ET Dice$\uparrow$} \\
\midrule
MISA-LDM
& \cistack{0.730}{[0.706,0.756]}
& \cistack{0.576}{[0.542,0.608]}
& \cistack{0.500}{[0.466,0.531]} \\
UniSyn
& \second{\cistack{0.754}{[0.730,0.780]}}
& \second{\cistack{0.605}{[0.574,0.636]}}
& \second{\cistack{0.533}{[0.500,0.565]}} \\
\textbf{Ours (cand.)}
& \best{\cistackb{0.773}{[0.749,0.796]}}
& \best{\cistackb{0.629}{[0.597,0.658]}}
& \best{\cistackb{0.565}{[0.536,0.597]}} \\
\bottomrule
\end{tabularx}
\caption{Tumor segmentation fidelity. Whole-tumor (WT), tumor-core (TC), and
enhancing-tumor (ET) Dice (95\% CIs, 480 held-out patients; dark: best, light:
second).}
\label{tab:downstream-segmentation}
\end{table}

\paragraph{Metrics and implementation.}
Our primary decision metric on accepted cases is action regret over feasible
actions,
\begin{equation}
R_{\rm act}=L_{\hat{a}}-\min_{a\in\mathcal{A}_{\rm ex}(S),\,F_a=1}L_a,
\label{eq:regret}
\end{equation}
so evidence earns credit only when it selects a better physical action
(abstention incurs the common keep-all refusal cost in all-case decision cost).
Secondary metrics include oracle-margin recovery, harmful-source recall, clean
false-drop rate, and BADE. Image fidelity is evaluated jointly via SSIM, peak
signal-to-noise ratio (PSNR), high-frequency error norm (HFEN), foreground
bias/contrast, lesion-local SSIM, and lesion-boundary error; selective
generation is evaluated via risk--coverage, area under the risk--coverage curve
(AURC), retained risk on accepted cases (RetRisk), and all-case expected
decision cost.

The verifier $\rho$ is a three-hidden-layer MLP (256--128--64, ReLU) with a
$|A|$-conditioned output head, and $\varphi$ is a two-layer MLP (128--64). All
MRI models train with Adam ($\text{lr}=10^{-4}$, batch size 32, 200 epochs,
seeds $\{42, 123, 2027\}$). Synthetic corruptions span mild, moderate, and
severe levels: misregistration (2--8\,mm), additive noise
($\sigma\in[0.05,0.25]$), motion blur (3--9\,px kernel), bias field
($[0.1,0.4]$), regional dropout ($[0.1,0.5]$), and cross-patient subject swap.
On four NVIDIA A100-80GB GPUs, lattice supervision executes roughly 18M
generator calls; proposer and verifier training takes $\approx$42 GPU-hours
and generator fine-tuning takes $\approx$28 GPU-hours across 270 training
patients. Single-case inference on one A100 takes $\approx$85\,ms for $K=3$ evidence
extraction and $\approx$18\,ms for final regeneration ($\approx$103\,ms).

\begin{figure*}[t]
\centering
\includegraphics[width=\textwidth]{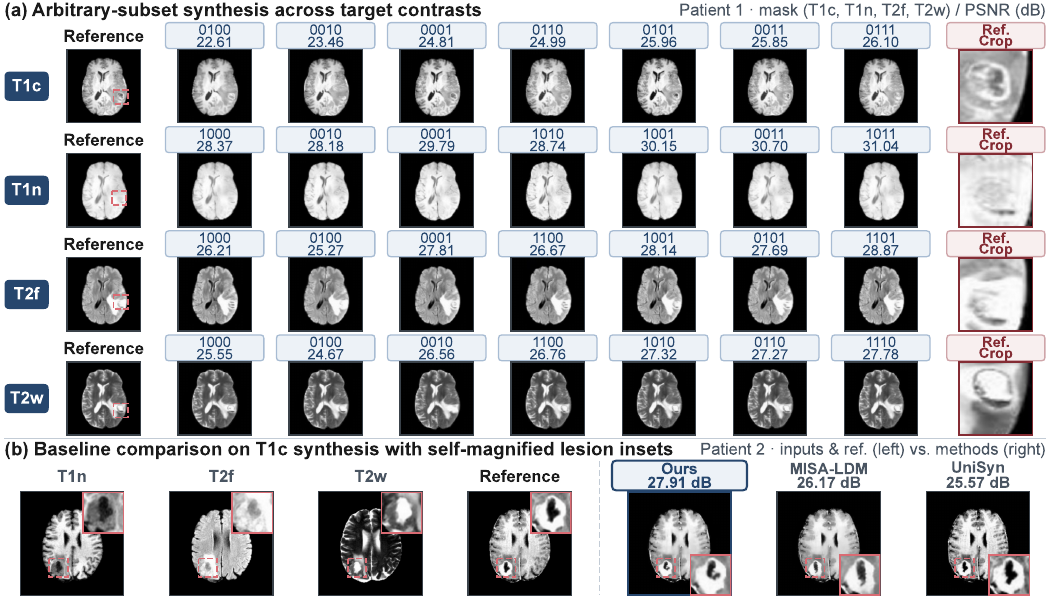}
\caption{Flexible-set synthesis examples (first two BraTS patients, seed 42,
central tumor slice, upright axial). (a) Arbitrary input subsets with mask
bit order (T1c, T1n, T2f, T2w), PSNR (dB) on $[0,1]$-scaled images, and
reference lesion crops; (b) T1c baseline comparison with self-magnified insets
(cohort fidelity and Dice in Tables~\ref{tab:backbone}, \ref{tab:downstream-segmentation}).}
\label{fig:generator-set-evidence}
\end{figure*}

\subsection{Is Source Harm Removable and Relational?}

To test whether corrupted sources cause recoverable fidelity loss and which
channel identifies them, we inject one known corruption (misregistration,
subject swap, noise, motion, bias field, or regional dropout) into BraTS native
T1 (T1n), contrast T1 (T1c), T2-weighted (T2w), and T2-FLAIR
(T2f)~\cite{menze2015brats}, comparing keep-all vs.\ label-informed deletion.

Across 480 patients, three seeds, and 103,680 paired $K=3$ cases,
label-informed deletion improves SSIM by $+0.0341$ (95\% CI $[0.0316,0.0367]$),
confirming substantial recoverable headroom (Table~\ref{tab:mri-premise},
Panel~A). Evidence effectiveness depends on the corruption mechanism
(Table~\ref{tab:mri-premise}, Panel~B; Figure~\ref{fig:quant-summary}a):
target-space relational evidence strongly outperforms unary statistics on
spatial inconsistencies (subject swap $+0.4195$, misregistration $+0.1604$),
whereas unary statistics dominate intensity and visibility defects (bias field
$-0.0948$, regional dropout $-0.1645$, noise $-0.3130$). Both the
family-equalized mean difference across all six families ($-0.0029$,
$p=0.8195$) and the case-weighted pooled difference ($-0.0142$, 95\% CI
$[-0.0370,0.0118]$) are inconclusive. Both channels are therefore complementary;
neither alone suffices across corruption types.

\begin{table}[t!]
\centering
\small
\setlength{\tabcolsep}{2.2pt}
\begin{tabularx}{\columnwidth}{l >{\centering\arraybackslash}X >{\centering\arraybackslash}X}
\toprule
\rowcolor{HouseHeaderTint}
\textbf{Corruption} & \textbf{Del.\ src.\ 0 ($\Delta$SSIM$\uparrow$)} &
\textbf{Del.\ src.\ 1 ($\Delta$SSIM$\uparrow$)} \\
\midrule
Motion & $+0.0168^{*}$ & $+0.0130^{*}$ \\
Ghosting & \second{$+0.0543^{*}$} & \second{$+0.0479^{*}$} \\
Resolution loss & $+0.0173^{*}$ & $+0.0128^{*}$ \\
Bias field & \cellcolor{HouseCoralTint}$-0.0054^{*}$ & \cellcolor{HouseCoralTint}$-0.0050^{*}$ \\
Noise & \best{$+0.2198^{*}$} & \best{$+0.2187^{*}$} \\
\bottomrule
\end{tabularx}
\caption{Generator-conditioned deletion utility (CodeBrain, 3,360 cases / 420
patients, two corrupted slots src.\ 0/1). $^{*}$: 95\% CI excludes zero; dark
shading indicates best and light shading indicates second best positive gains.}
\label{tab:router}
\end{table}

\begin{table}[t!]
\centering
\small
\setlength{\tabcolsep}{1.5pt}
\begin{tabularx}{\columnwidth}{l >{\centering\arraybackslash}X >{\centering\arraybackslash}X}
\toprule
\rowcolor{HouseHeaderTint}
\textbf{Metric} & \textbf{Delete src.\ 0} & \textbf{Delete src.\ 1} \\
\midrule
$\Delta$SSIM $\uparrow$
& \best{\cistackb{$+0.2198^{*}$}{$[0.2044,0.2354]$}}
& \best{\cistackb{$+0.2187^{*}$}{$[0.2033,0.2348]$}} \\
$\Delta$HFEN $\downarrow$
& \cellcolor{HouseCoralTint}\cistack{$+0.0208^{*}$}{$[0.0120,0.0297]$}
& \cellcolor{HouseCoralTint}\cistack{$+0.0248^{*}$}{$[0.0154,0.0340]$} \\
$\Delta$HF ret.\ $\uparrow$
& \cellcolor{HouseCoralTint}\cistack{$-0.0769^{*}$}{$[-0.0916,-0.0634]$}
& \cellcolor{HouseCoralTint}\cistack{$-0.0832^{*}$}{$[-0.0966,-0.0692]$} \\
$\Delta$Les.\ SSIM $\uparrow$
& \cistack{$-0.0038$}{$[-0.0097,0.0023]$}
& \cistack{$+0.0039$}{$[-0.0016,0.0099]$} \\
$\Delta$Les.\ bnd.\ $\downarrow$
& \cellcolor{HouseCoralTint}\cistack{$+0.0063^{*}$}{$[0.0023,0.0106]$}
& \cellcolor{HouseCoralTint}\cistack{$+0.0108^{*}$}{$[0.0065,0.0151]$} \\
\bottomrule
\end{tabularx}
\caption{Joint noise-deletion analysis. Patient-paired means with 95\% CIs
under noise and CodeBrain ($n=420$); arrows show favorable direction, $^{*}$:
CI excludes zero.}
\label{tab:noise-joint}
\end{table}

\begin{table*}[t!]
\centering
\small
\setlength{\tabcolsep}{1.6pt}
\begin{tabular*}{\textwidth}{l@{\extracolsep{\fill}} c c c c c c c}
\toprule
\rowcolor{HouseHeaderTint}
\textbf{Method} & \textbf{$R_{\rm act}\!\downarrow$} & \textbf{Recov.$\uparrow$} & \textbf{HarmRec$\uparrow$} & \textbf{CleanFD$\downarrow$} & \textbf{$D_{\rm BADE}\!\downarrow$} & \textbf{Coverage} & \textbf{RetRisk$\downarrow$} \\
\midrule
\tablegroup{8}{A. Full-pipeline evaluation}\\
Keep-all
& \cistack{0.0359}{[0.0317,0.0403]}
& --
& \cistack{0.0000}{[0,0]}
& \cistack{0.0000}{[0,0]}
& \cistack{0.0000}{[0,0]}
& 1.0000
& \cistack{0.0359}{[0.0317,0.0403]} \\
Matched-soft
& \cistack{0.0183}{[0.0145,0.0221]}
& \cistack{0.4903}{[0.384,0.595]}
& \cistack{0.3778}{[0.293,0.461]}
& \cistack{0.0547}{[0.035,0.075]}
& \cistack{0.0039}{[0.0021,0.0056]}
& 1.0000
& \cistack{0.0183}{[0.0145,0.0221]} \\
\textbf{QCSI (full-hard)}
& \second{\cistackb{0.0088}{[0.0055,0.0122]}}
& \second{\cistackb{0.7549}{[0.650,0.848]}}
& \second{\cistackb{0.7067}{[0.620,0.790]}}
& \cistack{0.0752}{[0.051,0.099]}
& \second{\cistackb{0.0020}{[0.0008,0.0032]}}
& \cistack{0.9111}{[0.844,0.967]}
& \second{\cistackb{0.0069}{[0.0036,0.0101]}} \\
\textbf{QCSI+VIPR}
& \best{\cistackb{0.0068}{[0.0037,0.0100]}}
& \best{\cistackb{0.8106}{[0.712,0.907]}}
& \best{\cistackb{0.7269}{[0.634,0.822]}}
& \cistack{0.0677}{[0.044,0.091]}
& \best{\cistackb{0.0017}{[0.0005,0.0028]}}
& \cistack{0.9333}{[0.878,0.978]}
& \best{\cistackb{0.0054}{[0.0026,0.0081]}} \\
Oracle \textit{(ideal bound)} & 0.0000 & 1.0000 & 1.0000 & 0.0000 & 0.0000 & 1.0000 & 0.0000 \\
\midrule
\tablegroup{8}{B. Capacity-matched comparator ablation}\\
Unary-threshold
& \cistack{0.0152}{[0.0115,0.0190]}
& --
& \cistack{0.4278}{[0.348,0.504]}
& \cistack{0.0808}{[0.057,0.108]}
& \cistack{0.0042}{[0.0023,0.0059]}
& 1.0000
& -- \\
DyMo-adapted
& \cistack{0.0169}{[0.0131,0.0205]}
& --
& \cistack{0.3881}{[0.304,0.464]}
& \cistack{0.0676}{[0.043,0.092]}
& \cistack{0.0049}{[0.0030,0.0065]}
& 1.0000
& -- \\
\bottomrule
\end{tabular*}
\caption{Learned policy and comparators on 90 locked patients (10,000
bootstrap 95\% CIs; Recov.: oracle-margin recovery; DyMo-adapted
from~\citealt{du2026inference}). Panel~A evaluates the full pipeline; Panel~B
fixes cases, seeds, calibration, capacity, and training. Dark/light shading
marks best/second non-trivial policy on $R_{\rm act}$, Recov., HarmRec,
$D_{\rm BADE}$, RetRisk (excluding CleanFD, Coverage, keep-all's trivial zeros,
and strict min-loss oracle).}
\label{tab:policy}
\end{table*}

\subsection{Does a Corruption Label Determine Action Utility?}

Before evaluating interventions, Table~\ref{tab:backbone} declares the
candidate generator's baseline profile: its SSIM difference relative to the
reference is $+0.0016$ (95\% CI $[-0.0025,0.0058]$, inconclusive), while it is
weaker in high-frequency (HF) retention ($-0.0827$) and lesion boundary
($-0.0101$). Qualitative flexible-set syntheses appear in
Figure~\ref{fig:generator-set-evidence}, and downstream tumor segmentation
Dice (a core endpoint in clinical and foundation-model medical segmentation
pipelines~\cite{lan2026practice,gao2026camyla,li2026dino}) is reported in
Table~\ref{tab:downstream-segmentation}.

We next evaluate 3,360 cases across 420 independent patients under the frozen
target-hidden CodeBrain generator (Table~\ref{tab:router}). Deleting inputs
corrupted by motion, ghosting, resolution loss, or noise significantly raises
SSIM, whereas deleting bias-field-corrupted inputs \emph{lowers} SSIM
($-0.0054$ and $-0.0050$ across the two source positions). A single action can
also move fidelity criteria in opposite directions: on the same 420 patients,
deleting noisy inputs raises SSIM by nearly $+0.22$ ($+0.2198$, $+0.2187$) while
simultaneously degrading HFEN, HF retention, and lesion-boundary accuracy
(Table~\ref{tab:noise-joint}).

These two findings reinforce one another: local smoothing may inflate global
SSIM gains after deletion without preserving diagnostic boundary structure,
and bias-field deletion harms SSIM even though four other labeled corruptions
benefit. Neither the corruption label nor any single global metric suffices to
determine action utility; both the executing generator and structural
guardrails must enter the decision.

\subsection{Learned Source-Action Evaluation}
\label{sec:policy-eval}

On the locked 90-patient test cohort, Table~\ref{tab:policy} and
Figure~\ref{fig:quant-summary}b test whether the full QCSI pipeline approaches
the executable-loss oracle and outperforms capacity-matched alternatives
across all four contracts. Matched-soft shares evidence, capacity, cases, seeds, optimization, and
calibration with QCSI, contrasting full physical deletion with soft attenuation.

QCSI reduces action regret by 75\% relative to keep-all ($0.0359\!\to\!0.0088$,
$\Delta R_{\rm act}=0.0271$, with non-overlapping 95\% CIs $[0.0055,0.0122]$
vs.\ $[0.0317,0.0403]$) and by 52\% relative to matched-soft
($0.0183\!\to\!0.0088$, $\Delta R_{\rm act}=0.0095$, vs.\ $[0.0145,0.0221]$).
Harmful-source recall reaches 0.7067 ($[0.620,0.790]$) at a 0.0752 clean
false-drop rate. Low BADE (0.0020, 95\% CI $[0.0008,0.0032]$) confirms that
adding and then physically dropping a harmful source closely matches never
having added it, whereas matched-soft leaves residual feature leakage (BADE
0.0039) and recovers less than half the oracle margin ($R_{\rm act}=0.0183$,
Recov.\ 0.4903). QCSI operates at 0.9111 coverage ($[0.844,0.967]$), abstaining
on the 8.9\% of cases where Eq.~\eqref{eq:certified-policy} certifies neither a
beneficial drop nor keep-all. Adding training-only VIPR (QCSI+VIPR) further
lowers regret to 0.0068 ($[0.0037,0.0100]$) and raises harmful-source recall to
0.7269 while improving an independent non-CLIP semantic judge by $+0.022$ Dice
(95\% CI $[0.015,0.029]$).

\paragraph{Selective risk.}
At matched coverage $\coverage=0.92$, QCSI lowers retained risk by 69\% (from
0.0241 to 0.0074). Its AURC drops from 0.0247 (keep-all) to 0.0082, and
all-case expected decision cost under keep-all refusal cost drops from 0.0247
to 0.0101, satisfying all four contracts.

\paragraph{Comparator ablation and calibration coverage.}
Under matched cases, seeds, calibration, and compute (Table~\ref{tab:policy},
Panel~B), both unary-threshold and DyMo-adapted~\cite{du2026inference} improve
over keep-all but fall well short of QCSI's harmful-source recall: unary
thresholding misses clean-looking harmful inputs, while DyMo-adapted attains
lower harmful-source recall than QCSI (0.3881 vs.\ 0.7067). Across the lattice,
simultaneous Bonferroni bounds achieve empirical joint coverage of 0.852 (95\%
CI $[0.816,0.888]$) against the 0.90 nominal target. Decomposing by action
cardinality shows that the primary keep and single-drop path achieves 0.89
(95\% CI $[0.865,0.915]$), whose 95\% CI includes the 0.90 nominal target,
whereas double-drop cells attain 0.78 alongside small calibration counts
($n=18$, fewer than 20 examples). Empirical coverage thus includes the nominal
target on the primary keep/single-drop path while under-covering in sparse
double-drop cells.

\subsection{What Transfers Across Imaging Physics?}

Because Tiers~1--3 use synthetic MRI corruptions, Tier~4 tests the same
keep/drop contracts under natural clouds, distinct physics, Set-NAF, and
symmetric $K=2$ geometry where relational cues tie (Proposition~\ref{prop:k2-sym}).

\begin{table}[t!]
\centering
\small
\setlength{\tabcolsep}{2.5pt}
\subpanel{A. Intervention premise and evidence}
\begin{tabularx}{\columnwidth}{l >{\centering\arraybackslash}X c}
\toprule
\rowcolor{HouseHeaderTint}
\textbf{Endpoint} & \textbf{Estimate [95\% CI]} & \textbf{$n$} \\
\midrule
Optical-drop $\Delta$SSIM & \cellcolor{HouseCoralTint}\textbf{$-0.0074$}\;$[-0.0111,-0.0037]$ & 13 \\
Pair AUROC/AUPRC & $0.7593/0.7943$ & 27 \\
Unary AUROC/AUPRC & \best{$1.0000/1.0000$} & 27 \\
Keep-all SSIM $\uparrow$ & $0.3826\;[0.3597,0.4046]$ & 43 \\
Design MDE & $0.0054$ SSIM & 13 \\
Held-out patches & 29,335 patches & 43 \\
\bottomrule
\end{tabularx}

\subpanel{B. DSen2-CR fixed-fusion fidelity}
\begin{tabularx}{\columnwidth}{l >{\hsize=0.82\hsize\centering\arraybackslash}X >{\hsize=1.18\hsize\centering\arraybackslash}X}
\toprule
\rowcolor{HouseHeaderTint}
\textbf{Metric} & \textbf{ROI mean} & \textbf{95\% CI} \\
\midrule
SSIM $\uparrow$ & $0.9113$ & $[0.9026,0.9213]$ \\
PSNR (dB) $\uparrow$ & $33.3977$ & $[32.5075,34.3442]$ \\
MAE $\downarrow$ & $0.0160$ & $[0.0142,0.0179]$ \\
SAM (degrees) $\downarrow$ & $5.4899$ & $[4.9211,5.9782]$ \\
Edge error $\downarrow$ & $0.0279$ & $[0.0250,0.0308]$ \\
Radiometric bias $\downarrow$ & $0.0065$ & $[0.0055,0.0076]$ \\
\bottomrule
\end{tabularx}
\caption{SEN12MS-CR held-out ROI means with 95\% CIs (AUPRC: precision--recall
AUC; MAE: mean abs.\ error; MDE: min.\ detectable effect; SAM: spectral angle).}
\label{tab:sar-evidence}
\end{table}

\begin{figure}[t]
\centering
\includegraphics[width=0.72\columnwidth]{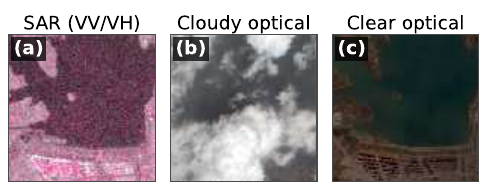}
\caption{Real SEN12MS-CR triplet (SAR, cloudy optical, clear reference) from a
training record; not a held-out output.}
\label{fig:sen12mscr-triplet}
\end{figure}

We construct a leakage-free 114/18/43 ROI-disjoint split over 122,217 aligned
triplets (175 ROIs) from SEN12MS-CR~\cite{ebel2020sen12mscr}
(Figure~\ref{fig:sen12mscr-triplet}). Eligibility was frozen before testing: 16
of 43 ROIs are prespecified cloud-free; among 27 eligible ROIs, 13 meet the
heavy-cloud criterion (cloud fraction ${>}0.3$, optical-to-clear SSIM ${<}0.5$)
and 14 lie in the intermediate regime, with no post-hoc relabeling.

Although unary cloud recognition is perfect (AUROC/AUPRC 1.0000/1.0000),
deleting cloudy optical inputs across the 13 prespecified ROIs changes mean
Set-NAF SSIM by $-0.0074$ (95\% CI $[-0.0111,-0.0037]$;
\mbox{Table~\ref{tab:sar-evidence}}, Panel~A), a negative mean effect whose
95\% CI lies strictly below zero (exceeding the 0.0054 design MDE in
magnitude). Pairwise evidence reaches 0.7593/0.7943, yet symmetric $K=2$ cannot
assign blame without unary cues (Proposition~\ref{prop:k2-sym}), while DSen2-CR
(\mbox{Table~\ref{tab:sar-evidence}}, Panel~B) stays strong, decoupling cloud
detection from deletion utility.

\paragraph{Unadapted QCSI transfer.}
Transferred frozen from MRI without adaptation, QCSI abstains on all 13
heavy-cloud ROIs ($\mathcal{F}=\varnothing$, as no subset satisfies $\gamma_t$
under Set-NAF's SSIM distribution). Across the 14 intermediate ROIs, it keeps
all sources on 11 and abstains on 3, yielding 0.41 coverage across 27 eligible
ROIs with retained risk 0.0021 (95\% CI $[0.0006,0.0036]$). Empirical
feasibility certification thus refuses a negative-utility intervention rather
than blindly transferring an MRI-learned deletion rule.

\section{Discussion and Conclusion}

Three boundaries govern scope: MRI experiments use synthetic corruptions,
larger cohorts would narrow calibration intervals in sparse double-drop cells,
and our candidate generator's baseline HF and boundary weaknesses
(Table~\ref{tab:backbone}) align with noise-deletion side effects. Across four
tiers, one principle holds: recoverable harm exists, corruption labels do not
determine deletion utility, and physical set intervention with empirical
feasibility certification cuts action regret by 75\% over keep-all and 52\%
over soft attenuation on the 90-patient synthetic-corruption MRI test cohort
while abstaining across all 13 prespecified heavy-cloud SAR--optical ROIs.
Source reliability is thus not a static attribute, but a property of an
executable decision jointly governed by generator, domain, and criterion.

\section*{Acknowledgments}
This work was supported in part by the National Natural Science Foundation of
China (General Program, Grant No.~82372052; Joint Fund, Grant No.~U24A20757),
and by the Taishan Industrial Experts Program under Grant~tscx202312131.

\bibliography{ToKeepOrDrop_arXiv}
\end{document}